\documentclass[11pt]{article}
\usepackage[margin=1in]{geometry}
\usepackage{amsmath,amssymb,booktabs,graphicx,microtype,hyperref}
\hypersetup{colorlinks=true,linkcolor=blue,citecolor=blue,urlcolor=blue}
\title{When Does Task Alignment Survive Distribution Shift?\\ A Controlled Low-Rank Feature Synthesis Benchmark}
\author{David Yang$^{1}$ \quad Lucas Tierney$^{1}$ \quad Nathan Madden$^{1}$\\[3pt]
Peng Yun$^{2}$ \quad James Wilson$^{1}$\\[6pt]
\small $^{1}$ Universit\'e de Montr\'eal, Montreal, Canada\\
\small $^{2}$ Fudan University, Shanghai, China}
\begin{document}
\maketitle
\begin{abstract}
Auxiliary prediction tasks can support feature synthesis, but their usefulness may depend on representation capacity and the reliability of paired supervision. Motivated by generation-aligned understanding in multimodal medical synthesis, we isolate these factors in an eight-dimensional linear Gaussian benchmark with four content factors and four nuisance factors. A frozen rank-constrained encoder is estimated from auxiliary supervision and a linear decoder is subsequently fitted on a disjoint, small labeled set. Across 20 independent seeds, clean content-aligned supervision at rank four yields target RMSE 0.2938 under the training correlation and 0.4088 under reversed content--nuisance correlation, compared with 0.5443 and 1.1361 for nuisance supervision. Replacing 90\% of auxiliary content labels with randomly reassigned rows increases the reversed-correlation error to 0.7045. The advantage is not universal: at rank two a direct target-trained representation outperforms aligned supervision, while at full rank the methods yield nearly identical errors. These results illustrate the interaction of objective alignment, pairing quality, and capacity in a transparent feature-level experiment, rather than establish a medical image generation system or a new learning architecture.
\end{abstract}
\noindent\textbf{Keywords:} auxiliary supervision; reduced-rank regression; distribution shift; representation learning; synthetic benchmark.

\section{Introduction}
Medical multimodal synthesis requires both preservation of patient-specific content and modification of modality-dependent appearance. SynerMedGen \cite{zhao} motivates aligning understanding objectives with the synthesis task through conditional target selection, modality identification, and transformation instruction alignment. Its high-dimensional learned models and paired images address a different scale of problem from the present study. Here we ask a narrower question: under a fixed bottleneck, when does auxiliary supervision preserve features useful for subsequent prediction, particularly when a correlation available during training changes at test time?

A representation trained to predict a nuisance factor may retain information correlated with the target in the training distribution. This makes training-distribution success insufficient evidence that the representation captures invariant information. Conversely, explicitly aligned auxiliary labels may be corrupted, or a small representation may prioritize the wrong directions even when all auxiliary factors are relevant. We compare these mechanisms in a deliberately small linear model, where supervision, capacity, and test correlation can be varied independently. The contributions are a reproducible factorial benchmark, a derivation of its rank-constrained encoder, and a paired analysis that includes unfavorable cases for aligned supervision. We do not claim that these mechanisms or the underlying estimator are novel.

\section{Related work}
Reduced-rank regression provides an established framework for predicting multivariate responses with a restricted coefficient rank \cite{izenman}. Principal-component analysis, in contrast, chooses directions of high input variance rather than high prediction utility. Multi-task learning studies also emphasize that related prediction objectives need not cooperate in a shared network \cite{standley}. Shortcut learning motivates testing whether useful training correlations survive distribution changes \cite{geirhos}. Distribution shift provides a further challenge: a predictor trained under one joint distribution can exploit correlations that fail in another. Our study combines these issues with the task-alignment motivation of \cite{zhao}, but does not implement its visual-language tasks, mixture-of-transformer architecture, or latent-space flow matching. We use continuous auxiliary labels to test a limited analogue of alignment. The term synthesis refers to recovery of a specified target feature vector, not a pixel image.

\subsection{Shared representations and generative objectives}
Classical multitask learning uses related supervision as an inductive bias \cite{caruana}, while task grouping studies demonstrate that supervision sharing is a design decision rather than a universal improvement \cite{standley}. Large-scale image--text representation learning uses paired descriptions to construct transferable features \cite{radford,jia}. These studies motivate distinguishing semantic compatibility from exact pairing reliability: a text description may be useful on average but fail to identify the content of an individual example. Our replacement mechanism is deliberately more restrictive than natural language noise; it removes the intended row correspondence while leaving the marginal label distribution approximately unchanged. It is not a model of the full noise distribution in medical reports.

Conditional image translation with paired supervision and cycle-consistent translation without paired supervision illustrate two distinct mechanisms for mapping between visual domains \cite{isola,zhu}. Our task is neither adversarial translation nor unpaired image learning: it estimates a continuous target vector using a fixed linear decoder. The simple setting allows the influence of supervision on the available subspace to be separated from the choice of generative architecture. It does not establish that the same ranking will be obtained with adversarial, diffusion, or autoregressive objectives.

World models provide a broader motivation for shared latent states that can support prediction or simulation \cite{ha}. In radiographic AI, MedDream \cite{meddream} learns a shared continuous latent representation from paired radiograph--text observations for clinical reasoning and report-conditioned evidence generation. This is particularly relevant to the question of whether a shared state retains information required by distinct readouts. Our benchmark isolates the much narrower issue of whether an auxiliary objective retains target-relevant coordinates when a correlation changes. We neither train nor evaluate MedDream; a linear four-coordinate target is not a clinical state, and the benchmark contains no report generation, image synthesis, temporal dynamics, or evidence of clinical validity.

\subsection{Subspace estimation and distribution robustness}
The rank restriction connects our encoder with the low-rank approximation theorem of Eckart and Young \cite{eckart}. Canonical correlation analysis \cite{hotelling} also uses cross-covariance structure, but it normalizes both sets of variables; the present procedure whitens only the source and uses the original label weighting. PCA preserves variance rather than supervised utility \cite{jolliffe}. These differences matter when content and nuisance features have unequal measurement noise or downstream weights. Invariant risk minimization \cite{arjovsky}, group distributionally robust optimization \cite{sagawa}, and the WILDS benchmark \cite{koh} address generalization under changes in environment or group distribution. Domain adaptation theory \cite{bendavid} distinguishes source error from discrepancies across domains. In contrast, the present estimators see only one training correlation and do not use target-environment labels or explicitly optimize an invariance criterion. Reversed correlation is an intervention on a known synthetic joint distribution, not a claim to reproduce natural clinical shift.

\section{Methods}
\subsection{Synthetic data and interventions}
For each independently generated row let $c,v\sim\mathcal N(0,I_4)$, where $c$ denotes content. Define nuisance $n=\rho c+\sqrt{1-\rho^2}v$, source observations $x=[c+0.45\epsilon_c,\ n+0.15\epsilon_n]$, and target $y=Dc$ with $D=\mathrm{diag}(1,0.8,0.6,0.4)$. All noise vectors are independent standard Gaussian draws. The target weights deliberately break the symmetry between content coordinates. The training correlation is $\rho=0.7$; held-out tests use $\rho\in\{0.7,0,-0.7\}$. These are correlation shifts rather than changes in the measurement noise or target definition.

Each seed generates 1,024 auxiliary training rows, 64 disjoint target-training rows, and 2,048 test rows per correlation. Aligned labels are $c+0.2\eta_c$, nuisance labels are $n+0.2\eta_n$, and mixed labels concatenate both divided by $\sqrt{2}$. The scaling assigns equal nominal weights to the two four-dimensional blocks. To intervene on pairing, choose a random permutation of row indices, replace the first $\lfloor qN\rfloor$ auxiliary content-label rows by values from a second independent random permutation of all labels, and leave the remaining rows intact. We use $q=0,0.5,0.9$. Reassignments may include accidental self-matches; $q$ is the fraction selected for replacement, not an exact mismatch fraction. The same permutations are used across ranks and replacement levels within each seed. Nuisance labels, target training, and test sets are unchanged by this intervention.

\subsection{A frozen rank-constrained encoder}
Let $X$ be centered auxiliary source data, $Z$ the centered auxiliary labels, $S=X^TX/N$, and $W=S^{-1/2}$ (eigenvalues floored at $10^{-10}$). The whitened source is $X_w=XW$. Consider the rank-constrained regression problem
\begin{equation}
 \min_{\mathrm{rank}(B)\le r}\ \frac{1}{N}\|Z-X_wB\|_F^2.
\end{equation}
Because $X_w^TX_w/N=I$ for nonsingular empirical covariance, completing the square gives an equivalent approximation of $M=X_w^TZ/N$ by a rank-$r$ matrix in Frobenius norm. For $M=U\Sigma V^T$, one solution is $B_r=U_r\Sigma_rV_r^T$. We retain the feature map
\begin{equation}
 h_r(x)=(x-\bar x)WU_r.
\end{equation}
The derivation is exact in the nonsingular case; the numerical floor protects whitening. When $r$ exceeds the auxiliary response dimension, the SVD supplies an orthogonal completion without predictive information from the auxiliary task. We use $r=2,4,8$ and freeze the encoder before fitting the downstream decoder.

For the target-training feature matrix $H$ and response $Y$, center both and solve
\begin{equation}
 \widehat C=(H_c^TH_c/m+10^{-3}I)^{-1}H_c^TY_c/m.
\end{equation}
The prediction is $\widehat y=\bar y+(h_r(x)-\bar h)\widehat C$. This separate ridge fit allows the representation to transfer to a target with different weights and few target examples. The ridge penalty is applied in feature coordinates, so its effect is not exactly invariant to whitening.

\subsection{Comparison configurations}
\begin{table}[h]
\centering\small
\caption{Encoders and information available to each configuration. Every decoder uses the same 64 target-training rows.}
\begin{tabular}{lll}\toprule
Method & Encoder training signal & Encoder data \\\midrule
Aligned & Noisy content labels & 1,024 auxiliary rows\\
Nuisance & Noisy nuisance labels & 1,024 auxiliary rows\\
Mixed & Both label blocks & 1,024 auxiliary rows\\
PCA & Input variance, no labels & 1,024 auxiliary rows\\
Direct & Weighted target labels & 64 target-training rows\\\bottomrule
\end{tabular}
\end{table}
For PCA, use the leading eigenvectors of the centered source covariance without whitening. Direct uses the same supervised encoder construction but with the downstream source--target pairs; its encoder and decoder are trained on the same 64 rows. This baseline therefore has fewer total labeled examples but direct access to task weights. The aligned versus nuisance contrast holds the auxiliary sample size and encoder procedure fixed. The direct and PCA comparisons are informative controls rather than matched-information comparisons.

\subsection{Evaluation and reproducibility}
For each held-out set, define $\mathrm{RMSE}=\sqrt{\sum_{i,j}(\hat y_{ij}-y_{ij})^2/(4N_{\mathrm{test}})}$. All quantities are dimensionless. The primary descriptive comparison is aligned minus nuisance at rank four with clean pairing under reversed correlation. Seed-level differences are paired because methods share the same inputs and target draws. For $S=20$ seeds, the mean $\bar d$ and interval $\bar d\pm t_{0.975,S-1}s_d/\sqrt{S}$ describe Monte Carlo variability; no multiplicity adjustment is used. The design is exploratory and not preregistered; all configured conditions are retained. Seeds 2100--2119 yield 122,880 unique test rows over three correlations, with the same rows reused across methods, ranks, and pairing conditions. The accompanying Python script generates the seed metrics, summary, contrasts, and all figures.

\section{Results}
\subsection{Clean pairing and test correlation}
\begin{table}[h]
\centering\small
\caption{Mean target RMSE (95\% Monte Carlo half-width) at rank four and clean pairing. Lower is better.}
\begin{tabular}{lrrr}\toprule
Method & $\rho=0.7$ & $\rho=0$ & $\rho=-0.7$\\\midrule
Aligned & 0.2938 (0.0023) & 0.3559 (0.0030) & 0.4088 (0.0043)\\
Nuisance & 0.5443 (0.0040) & 0.8913 (0.0103) & 1.1361 (0.0180)\\
Mixed & 0.3946 (0.0027) & 0.6581 (0.0039) & 0.8424 (0.0066)\\
PCA & 0.3339 (0.0028) & 0.5229 (0.0067) & 0.6595 (0.0043)\\
Direct & 0.3047 (0.0029) & 0.3745 (0.0105) & 0.4329 (0.0157)\\\bottomrule
\end{tabular}
\end{table}

At rank four the aligned configuration has the lowest mean error in all three clean-pairing test settings (Table 2 and Figure 1). Under the training correlation its mean advantage over nuisance is $-0.2505$ (95\% paired interval $[-0.2555,-0.2454]$). With independent nuisance it is $-0.5355$ ($[-0.5464,-0.5245]$), and with reversed correlation it is $-0.7274$ ($[-0.7460,-0.7087]$). All five configurations deteriorate when the correlation reverses; alignment is therefore not equivalent to invariance. The mixed objective is less effective than clean aligned supervision in this rank-four setting, consistent with competition for limited feature capacity.
\begin{figure}[h]
\centering\includegraphics[width=\textwidth]{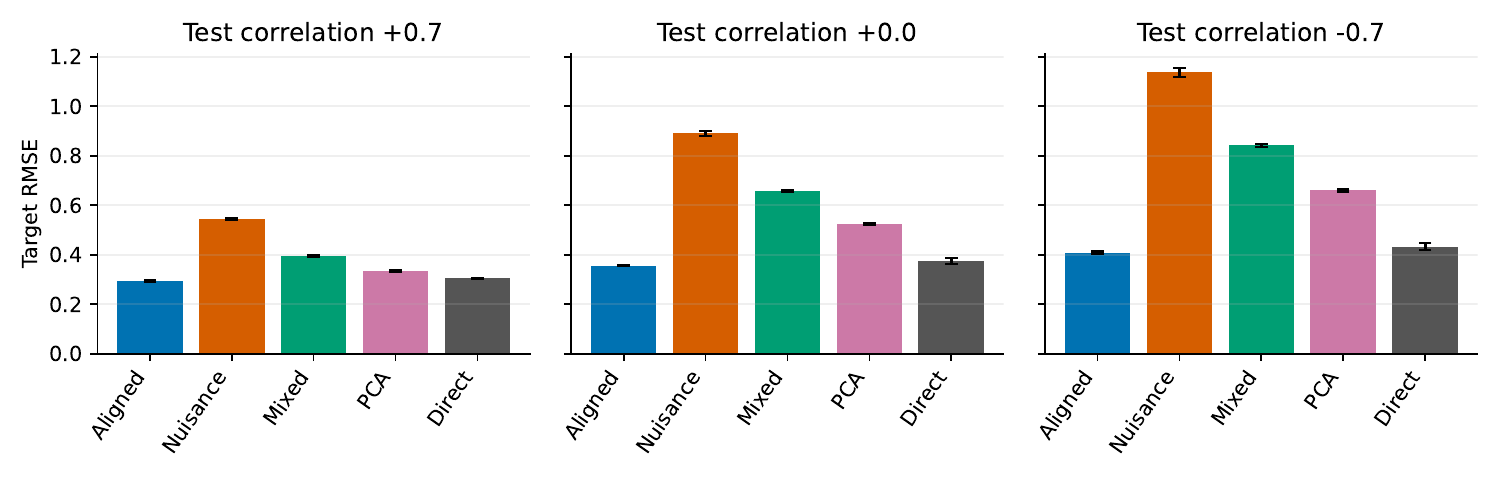}
\caption{Target prediction errors for clean pairing and rank four. Bars are means over 20 seeds; error bars denote unadjusted 95\% Monte Carlo intervals. The same training distribution is used for every panel.}
\end{figure}

\subsection{Pairing reliability and capacity}
\begin{figure}[h]
\centering\includegraphics[width=\textwidth]{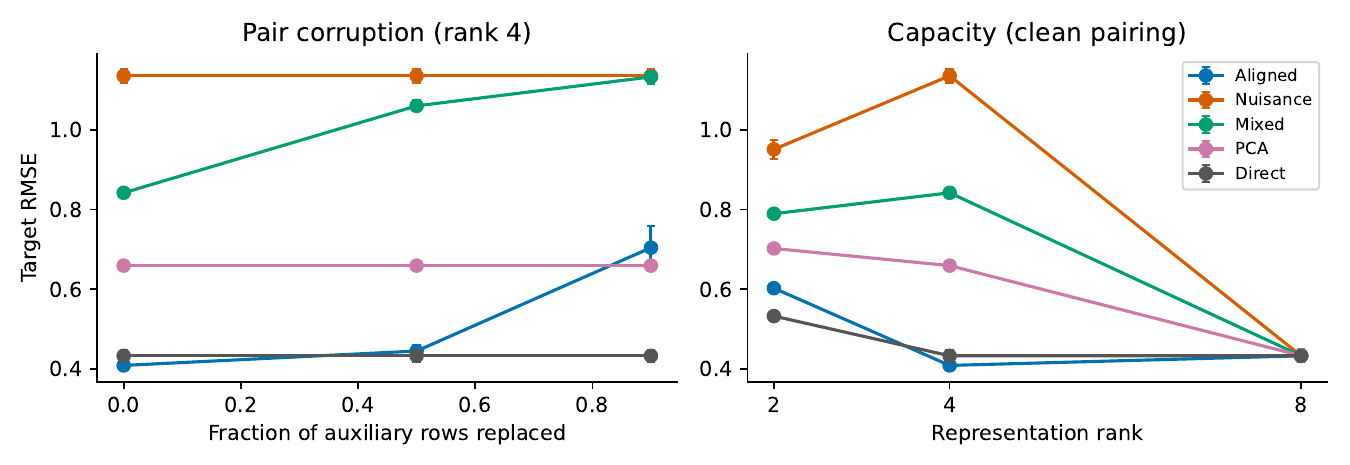}
\caption{Reversed-correlation results. Left: replacing auxiliary content-label rows while holding the test set and decoder training fixed. Right: changing representation rank under clean pairing. Curves connect discrete settings.}
\end{figure}
Under reversed correlation, aligned rank-four RMSE rises from 0.4088 (clean pairing) to 0.4449 at 50\% replacement and 0.7045 at 90\% replacement. Nuisance, PCA and Direct do not use corrupted labels and remain unchanged across the replacement intervention. The clean aligned method does not dominate across capacity settings. At rank two, aligned RMSE is 0.6028 while Direct achieves 0.5327. At rank eight, all five errors are approximately 0.433. These comparisons highlight that task weighting matters under a severe bottleneck and that at full rank the decoder can access every source direction. Minor full-rank differences are consistent with feature-coordinate regularization and the different covariance estimates, not evidence of distinct retained subspaces.

\section{Discussion}
The example illustrates three separable mechanisms. First, a nuisance objective can produce an adequate but fragile representation if content and nuisance are correlated in training. Second, alignment with the content factors does not protect against all distribution shift, because source noise makes correlated nuisance information useful even for predicting content. Third, corrupting the correspondence reduces the empirical cross-covariance signal and can destabilize the estimated auxiliary subspace. In expectation, independently reassigned labels attenuate the aligned cross-covariance by approximately $1-q$; at finite sample size the residual estimation error is not attenuated in the same manner. This provides a plausible explanation for the worsening under extensive row replacement.

The rank-two result also exposes a distinction between relevant supervision and objective-specific supervision. The auxiliary content task weights all content coordinates equally, whereas the downstream target weights vary. Directly fitting a bottleneck to the weighted target can prioritize dimensions with larger downstream loss, although it uses fewer examples. At rank eight, the invertible representation removes the dimensional bottleneck, substantially reducing the effect of auxiliary supervision. These properties are expected from classical linear regression; the numerical contribution is their joint demonstration in a controlled setting.

\subsection{Limitations}
The data are generated from a Gaussian factor model, not anatomical images, clinical reports, or patient records. Neither a medical multimodal language model nor a diffusion or flow-matching system is trained. The paired-label corruption is a simplified random reassignment process and cannot represent all alignment errors in imaging. Only one training correlation, noise configuration, set of target weights, and downstream sample size are explored. The seed intervals quantify simulator variability, not a population-level clinical uncertainty. The small benchmark does not establish general superiority, state-of-the-art performance, or clinical usefulness. A follow-up should include prospectively defined hyperparameter sweeps, realistic paired image perturbations, and independently obtained external data.

\section{Conclusion}
In this synthetic low-rank benchmark, auxiliary supervision aligned to content is more useful than nuisance supervision at rank four, including under correlation reversal. However, its performance deteriorates under corrupted pairing, and direct target supervision is preferable at rank two in the reversed-correlation setting. Task alignment should be evaluated jointly with bottleneck capacity, pairing reliability, and distribution shift rather than assumed to provide invariance.

\section*{Declarations}

\textbf{Ethics approval and consent to participate.}
Not applicable. This study uses exclusively synthetic data
and does not involve human or animal participants, patient
records, clinical images, or medical datasets.

\textbf{Consent for publication.}
Not applicable.

\textbf{Data and code availability.}
The reproducibility archive contains the synthetic data
generator, evidence allocation algorithms, simulation code,
numerical results, statistical summaries, and figure generation
scripts. All synthetic data can be regenerated using the
specified simulation parameters and random seeds. No external
datasets are required to reproduce the experiments.

\textbf{Competing interests.}
The authors declare that they have no competing interests.

\textbf{Funding.}
This research received no external funding.

\textbf{Authors' contributions.}
David Yang contributed to the conceptualization and methodology.
Lucas Tierney contributed to the mathematical formulation
and theoretical analysis. Nathan Madden conducted the
computational experiments and analyzed the results.
Peng Yun contributed to synthetic data generation and
experimental validation. James Wilson contributed to the
interpretation of results and manuscript revision.
All authors reviewed and approved the final manuscript.

\appendix
\section{Population analysis of the synthetic shift}
\subsection{Cross-covariance and pairing reliability}
For a population calculation, define $\alpha=1+0.45^2$ and $\beta=1+0.15^2$. The source covariance and the source--target covariance at correlation $\rho$ are
\begin{equation}
S_\rho=\begin{pmatrix}\alpha I_4&\rho I_4\\\rho I_4&\beta I_4\end{pmatrix},\qquad K_\rho=\begin{pmatrix}D\\\rho D\end{pmatrix}.
\end{equation}
The cross-covariance with clean content labels is $[I_4;\rho I_4]$ and with nuisance labels is $[\rho I_4;I_4]$. Label noise of zero mean does not change these population cross-covariances. The replacement scheme selects rows independently of their content. Under an ideal independent replacement model with probability $q$, the content cross-covariance becomes $(1-q)[I_4;\rho I_4]$. The implemented finite-sample permutation scheme approximates this calculation, with accidental self-pairs and dependent reassignments. Consequently, at $q<1$ the population content-only singular subspace is unchanged by ideal replacement, although the cross-covariance magnitude shrinks. Empirical cross-covariance perturbations are then larger relative to its signal. This explains why a degradation with replacement need not imply a different population target subspace. For mixed labels, only one block is attenuated, so even the population weighting can change.

\subsection{Prediction risk under a changed correlation}
For a linear predictor $\hat y=B^Tx+b$ in the column-vector convention, the population mean squared error per target coordinate equals
\begin{equation}
R_\rho(B,b)=\tfrac14\left[\operatorname{tr}(D^2)-2\operatorname{tr}(B^TK_\rho)+\operatorname{tr}(B^TS_\rho B)+\|b\|_2^2\right].
\end{equation}
All population means are zero. Write $B=[B_c;B_n]$ for the two source blocks. With $B,b$ held fixed, subtraction at correlations $\rho$ and $\rho_0$ yields
\begin{equation}
R_\rho-R_{\rho_0}=\tfrac{\rho-\rho_0}{2}\left[\operatorname{tr}(B_c^TB_n)-\operatorname{tr}(B_n^TD)\right].
\end{equation}
Thus the shift penalty depends on the nuisance coefficients and their interaction with the content coefficients. A model with $B_n=0$ has constant risk over these correlation shifts. This is not a statement that content-only fitting always minimizes risk: in the training environment, nuisance measurements can reduce noise in estimates of content. A predictor with nonzero nuisance coefficients can therefore perform better in distribution and worse out of distribution. This analytical calculation concerns squared population risk rather than the seed-averaged empirical RMSE, so it is not a replacement for the simulation summaries.

At full rank, the encoder is invertible and does not discard any source coordinate. In the limit of an unregularized decoder, all invertible representations span the same class of linear predictors. With finite ridge regularization and different feature scales, exact equivalence need not hold. At rank two, target weighting makes content coordinates unequal in predictive utility; a direct target-trained encoder can prioritize the higher-weighted directions rather than preserving arbitrary auxiliary variation. These arguments explain the comparison design without claiming that the empirical ordering is guaranteed for every seed.
\section{Additional numerical summaries}
The tables below are computed from the existing seed-level CSV outputs, not from new samples. They report all methods across rank and pairing conditions at reversed correlation, and paired shift penalties at clean rank four. The latter contrasts reuse each seed's simulations and quantify the effect of the specified shift. These are exploratory Monte Carlo summaries; the repeated conditions are not independent replications.

\begin{table}[htbp]
\centering\small
\caption{Mean RMSE at reversed correlation, all ranks and replacement fractions. Lower is better.}
\begin{tabular}{rrrrrrr}\toprule
Rank & $q$ & Aligned & Nuisance & Mixed & PCA & Direct\\\midrule
2 & 0.0 & 0.6028 & 0.9515 & 0.7898 & 0.7026 & 0.5327\\
2 & 0.5 & 0.6042 & 0.9515 & 0.9155 & 0.7026 & 0.5327\\
2 & 0.9 & 0.7490 & 0.9515 & 0.9521 & 0.7026 & 0.5327\\
4 & 0.0 & 0.4088 & 1.1361 & 0.8424 & 0.6595 & 0.4329\\
4 & 0.5 & 0.4449 & 1.1361 & 1.0607 & 0.6595 & 0.4329\\
4 & 0.9 & 0.7045 & 1.1361 & 1.1335 & 0.6595 & 0.4329\\
8 & 0.0 & 0.4329 & 0.4329 & 0.4329 & 0.4332 & 0.4329\\
8 & 0.5 & 0.4329 & 0.4329 & 0.4329 & 0.4332 & 0.4329\\
8 & 0.9 & 0.4329 & 0.4329 & 0.4329 & 0.4332 & 0.4329\\
\bottomrule
\end{tabular}
\end{table}

\begin{table}[htbp]
\centering\small
\caption{Paired reversed-minus-training-correlation RMSE, clean rank four, across 20 seeds.}
\begin{tabular}{lrr}\toprule
Method & Mean difference & 95\% interval\\\midrule
Aligned & 0.1149 & [0.1099, 0.1200]\\
Nuisance & 0.5918 & [0.5741, 0.6096]\\
Mixed & 0.4478 & [0.4418, 0.4538]\\
PCA & 0.3256 & [0.3215, 0.3296]\\
Direct & 0.1282 & [0.1125, 0.1439]\\
\bottomrule
\end{tabular}
\end{table}

\end{document}